\documentclass{article}

\usepackage[T1]{fontenc}
\usepackage[utf8]{inputenc}
\usepackage{microtype}
\usepackage{graphicx}
\usepackage{booktabs}
\usepackage{multirow}
\usepackage{array}
\usepackage{amsmath}
\usepackage{amssymb}
\usepackage{hyperref}
\usepackage[capitalize,noabbrev]{cleveref}
\usepackage{amd}

\providecommand{\tightlist}{%
  \setlength{\itemsep}{0pt}\setlength{\parskip}{0pt}}

\hypersetup{
  pdftitle={Repo2Reproduce: Skill-Guided Reproduction of Research Results on AMD ROCm},
  pdfauthor={Chaitanya Manem et al.},
  colorlinks=true,
  linkcolor=blue,
  citecolor=blue,
  urlcolor=blue
}
\usepackage{microtype}
\usepackage{graphicx}
\usepackage{booktabs}
\usepackage{multirow}
\usepackage{array}
\usepackage{amsmath}
\usepackage{amssymb}
\usepackage{xcolor}
\usepackage[most]{tcolorbox}
\usepackage{xurl}
\usepackage[scaled=0.90]{inconsolata}
\usepackage{hyperref}

\definecolor{TextInk}{HTML}{1F2937}
\definecolor{ConfigBlue}{HTML}{2563EB}
\definecolor{ConfigTint}{HTML}{EFF6FF}
\definecolor{PortPurple}{HTML}{7C3AED}
\definecolor{PortTint}{HTML}{F5F3FF}
\definecolor{ResultTeal}{HTML}{0F766E}
\definecolor{ResultTint}{HTML}{F0FDFA}
\definecolor{ToolAmber}{HTML}{B45309}
\definecolor{ToolTint}{HTML}{FFFBEB}

\tcbset{
  skillcard/.style n args={2}{
    enhanced,
    breakable,
    colback=#2,
    colframe=#1!55!white,
    coltext=TextInk,
    boxrule=0.5pt,
    arc=2mm,
    left=2mm,
    right=2mm,
    top=5mm,
    bottom=2mm,
    before skip=8pt,
    after skip=8pt,
    borderline west={2.5pt}{0pt}{#1},
    attach boxed title to top left={
      xshift=3mm,
      yshift=-2mm
    },
    boxed title style={
      colback=#1,
      colframe=#1,
      boxrule=0pt,
      arc=1.5mm,
      width=\dimexpr\columnwidth-8mm\relax,
      left=1.5mm,
      right=1.5mm,
      top=0.8mm,
      bottom=0.8mm,
      halign=left
    },
    fonttitle=\bfseries\sffamily\footnotesize,
    coltitle=white,
    fontupper=\small
  },
  skillquote/.style n args={1}{
    enhanced,
    colback=white,
    colframe=#1!35!white,
    boxrule=0.4pt,
    arc=1mm,
    left=1.5mm,
    right=1.5mm,
    top=1.2mm,
    bottom=1.2mm,
    borderline west={1.2pt}{0pt}{#1},
    fontupper=\ttfamily\scriptsize
  },
  strategybox/.style n args={1}{
    enhanced,
    colback=white,
    colframe=#1!30!white,
    boxrule=0.4pt,
    arc=1mm,
    left=2mm,
    right=2mm,
    top=1.5mm,
    bottom=1.5mm,
    borderline west={1.2pt}{0pt}{#1},
    fontupper=\footnotesize
  }
}

\begin{document}

\pagestyle{fancy}
\fancyhf{}
\renewcommand{\headrulewidth}{0pt}

\renewcommand{\amdcorrespondingsymbol}{\ensuremath{\dagger}}
\amdtitlerunning{Repo2Reproduce: Skill-Guided Research Reproduction}
\newcommand{\AMDlogo}{%
  \includegraphics[height=0.28in]{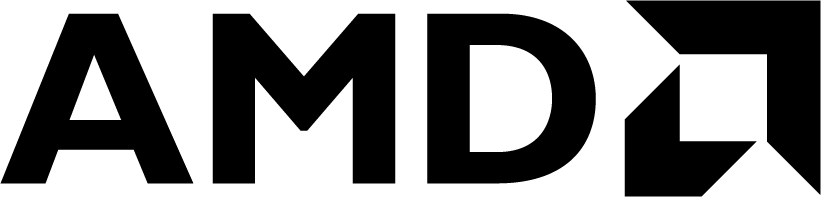}}

\onecolumn
\amdtitle{Repo2Reproduce: An Agentic System Guided by Skills and Tools for Reproducing ML Research on AMD ROCm}

\begin{amdauthorlist}
  \amdauthor{Chaitanya Manem}{amd}
  \amdauthor{Pretam Ray}{amd}
  \amdauthor{Gaurav Sarkar}{iiit} \\
  \amdauthor{Umang Pandey}{amd}
  \amdauthor{Pratik Prabhanjan Brahma}{amd}
  \amdauthor{Emad Barsoum}{amd}
\end{amdauthorlist}

\amdaffiliation{amd}{Advanced Micro Devices, Inc. (AMD)}
\amdaffiliation{iiit}{IIIT Hyderabad}
\amdkeywords{Research Reproducibility, Agentic Systems, AMD ROCm, GPU Portability}

\vskip 0.3in
\amdPrintAffiliationsInline

\begin{abstract}
Reproducing a published machine-learning result requires reconstructing a scientific protocol from evidence scattered across a paper, its appendices and associated code repository, then keeping that protocol intact while adapting the software to available hardware. While developing an automated workflow with general-purpose software coding agents, we observed three recurring failures: unconstrained agents skipped or reordered reproduction stages, selected convenient repository defaults instead of the settings authors reported, and finally if there is a need to rewrite kernels and libraries for reproducing results onto a different hardware platform, the performance could remain far from the paper target even if the agent produces a functionally correct port. In this paper, we describe the design and evaluation of \textbf{Repo2Reproduce}, a working agentic reproduction system built at AMD and being piloted with internal AI research and engineering teams, along with the lessons we learned building it. It empowers LLM calls with purpose-built skills for scientific configuration recovery, execution repair, and result verification, together with tools for repository analysis, controlled experiment execution, and porting repositories that may have CUDA-specific kernels to ROCm, using GEAK as a specialized tool. We also created \textbf{Repo2ReproduceBench}, a 25-task benchmark of research papers from top AI conferences to evaluate the performance of our agent. As compared against a general-purpose coding agent, Repo2Reproduce improves the overall claimed results match rate from 52\% to \textbf{84\%}. Additionally, we also discuss detailed case studies on selected repositories from the benchmark. We release our codebase here \href{https://github.com/AMD-AGI/Repo2Reproduce}{Repo2Reproduce}
\end{abstract}

\section{Introduction}
\label{introduction}

A reported machine-learning result can be independently evaluated only when another researcher can reconstruct and rerun the experiment that supports it. In practice, research papers often do not clearly present implementation and experimental details needed to recreate their reported results. The method, scientific settings, data preparation, execution commands, and evaluation procedure may be distributed across the paper, appendices, repository, configuration files, package defaults, and external artifacts. Consequently, reproducing ML research is not simply a matter of executing released code. It requires reconstructing the complete experimental setup and execution procedure from incomplete and sometimes conflicting evidence \citep{gundersen2018state,gundersen2018reproducible,pineau2021improving,raff2019step,fostiropoulos2023reproducibilityrequiresconsolidatedartifacts,falck2026replicate}.

Prior studies and our reproduction attempts identify the following recurring challenges in reproducing reported machine-learning results:

\begin{enumerate}
\def\labelenumi{\arabic{enumi}.}
\tightlist
\item
  \textbf{Target selection.} A paper may report dozens of results across models, datasets, ablations, and hardware scales. The reproducer must identify a feasible experiment that still tests a central contribution.
\item
  \textbf{Underspecified methods and settings.} Hyperparameters, seeds, stopping conditions, initialization procedures, and other scientifically relevant choices may be missing or described ambiguously.
\item
    \textbf{Inconsistent and scattered experimental details.} Experimental settings may be distributed across the paper, supplementary material, README, configuration files, and code defaults, where their values may conflict or correspond to different experiments.
\item
    \textbf{Incomplete implementations.} Released repositories may contain missing components, outdated scripts, undocumented modifications, or insufficient code and instructions to reproduce the reported result.
\item
  \textbf{Unavailable artifacts.} Datasets, checkpoints, pretrained models, credentials, and external services may be private, removed, gated, or insufficiently documented.
\item
  \textbf{Missing evaluation protocols.} Preprocessing, data splits, baseline configurations, metric definitions, aggregation procedures, and hyperparameter-search budgets may not be fully specified.
\item
  \textbf{Software and environment drift.} Dependency versions, APIs, compilers, build systems, and operating environments can change after publication and prevent the original workflow from executing.
\item
    \textbf{Randomness and statistical uncertainty.} Results can vary across random seeds, data ordering, model initialization, and nondeterministic GPU operations, making a single execution insufficient to establish that a reported result has been reproduced.
\item
  \textbf{Resource and platform constraints.} Reproduction may be infeasible when the original experiment requires unavailable accelerators, excessive computation time or memory, or software tied to a specific hardware platform. For example, code that depends on CUDA-specific libraries, APIs, or kernels may not run on ROCm without porting and validation.
\item
    \textbf{Determining reproduction success.} Papers rarely define how closely a reproduced result must match the reported value. Differences in metrics, aggregation, or accepted tolerance can therefore make it difficult to determine whether reproduction succeeded.
\end{enumerate}

Existing general-purpose coding agents are insufficient for scientific reproduction because they optimize for software completion, such as running a command or passing a test, rather than verifying that the execution represents the experiment reported in the paper \citep{jimenez2024swebench,starace2025paperbench,falck2026replicate}. An agent may use convenient defaults, reduce the workload, select a fallback implementation, or accept partial output as success, producing runnable code without reproducing the intended research claim.

We present \textbf{Repo2Reproduce}, an agentic system designed to preserve the scientific intent of an ML experiment from target selection through final result comparison. Repo2Reproduce combines LLM agents with purpose-built skills for scientific configuration recovery, execution repair, and result verification, together with tools for paper and repository analysis, environment construction, controlled execution, and hardware adaptation when required. A deterministic controller enforces stage order, validates typed outputs, and prevents operational repairs from silently changing the selected experiment. Repo2Reproduce is a working and evaluated system on an internal roadmap for release to research teams across AMD.

Repo2Reproduce does not claim to make every ML result reproducible. Rather, it addresses a defined subset of the broader reproduction problem by selecting a contribution-relevant target, reconciling paper-reported settings with the code repository, constructing an executable environment, performing bounded operational repairs, verifying completion, extracting metrics, and recording the provenance required to explain the final comparison. When the selected execution path contains CUDA-specific components, it can also invoke a ROCm-porting stage and use specialized existing tools such as GEAK for eligible Triton-kernel optimization. Hardware migration is therefore one conditional capability within the broader agentic system. Challenges outside this scope are reported as explicit assumptions or blockers rather than being interpreted as successful reproduction.

The design reflects three lessons from building end-to-end workflows with general-purpose coding agents. First, assigning the complete process to an LLM produced variable stage ordering, skipped steps, and premature conclusions. Repo2Reproduce therefore places workflow state, retries, completion rules, and validation under a deterministic controller while using agents for bounded interpretation and diagnosis. Second, agents often followed readily available README commands or default configurations without verifying that they matched the experimental settings reported by the authors. Repo2Reproduce therefore checks the configuration in both directions: it verifies that the execution uses the experimental settings reported by the authors, and that every scientifically relevant setting used by the code is supported by the paper or explicitly recorded as a conflict, missing detail, or code-derived fallback. Third, portability requires separate correctness and performance judgments. A hardware-adapted implementation may preserve numerical behavior without preserving performance, so Repo2Reproduce evaluates these outcomes independently and accepts optimization proposals only through separate validation and rollback checks.

We evaluate the complete methodology using \textbf{Repo2ReproduceBench}, a 25-task benchmark covering target selection, configuration recovery, environment construction, end-to-end execution, and claim-level comparison. Two tasks specifically evaluate cross-hardware portability, while three others assess multi-GPU workload capabilities. Across all 25 tasks, Repo2Reproduce increases the claim-level match rate from 52\% to 84\% compared with a general-purpose coding agent. Both portability-focused tasks satisfy the numerical-parity requirements, while their mixed performance agreement demonstrates why functional reproduction and performance portability must be reported separately. The evaluation is conducted on AMD Instinct\textsuperscript{TM} GPUs.

Our contributions are:

\begin{enumerate}
\def\labelenumi{\arabic{enumi}.}
\tightlist
\item
  \textbf{An end-to-end agentic system for ML research reproduction} that integrates target selection, scientific configuration recovery, environment construction, controlled execution and repair, and result verification within an inspectable workflow.
\item
  \textbf{A methodology for designing agentic systems with reproduction-specific skills and tools} that uses typed artifacts, ordered workflow stages, and validation checks to control the reproduction process.
\item
  \textbf{Repo2ReproduceBench, a 25-task benchmark for ML research reproduction,} covering the complete reproduction workflow and including two cross-hardware portability tasks and three multi-GPU workload tasks. We use the benchmark to quantitatively and qualitatively evaluate claim-level agreement and successful experiment completion.
\end{enumerate}

\section{Related Work}\label{related-work}

\textbf{Reproducibility in machine learning.} Prior studies show that AI papers frequently omit details needed to reconstruct methods, data, and experiments, motivating reproducibility checklists and artifact-release practices \citep{gundersen2018state, gundersen2018reproducible, pineau2021improving}. These efforts primarily improve how authors document experiments. Repo2Reproduce addresses the complementary problem faced by a downstream researcher: recovering a claim-level executable specification when the paper and released repository remain incomplete or inconsistent.

\textbf{Agents for software and machine-learning research.} SWE-bench evaluates agents on resolving repository issues, while MLAgentBench and MLE-bench evaluate iterative experimentation and machine-learning engineering \citep{jimenez2024swebench, huang2024mlagentbench, chan2025mlebench}. PaperBench evaluates replication of research papers from scratch, and LMR-BENCH evaluates reconstruction of masked language-modeling code \citep{starace2025paperbench, yan2025lmrbench}. Two recent systems are especially close to our setting. AutoReproduce mines implicit implementation knowledge from a paper's citation lineage, uses sampling-based unit tests during multi-agent code generation, and introduces a 13-paper benchmark that is also named ReproduceBench \citep{zhao2026autoreproduce}. Replica constructs 310 redacted-figure tasks from 100 papers and uses a rubric-based judge to post-train Faraday for one-hour, compute-constrained figure replication \citep{falck2026replicate}. AutoReproduce primarily evaluates generated code against curated reference implementations, whereas Replica permits faithful scaled-down experiments and judges the resulting figure and complete rollout. Repo2Reproduce instead starts from the full paper and its official repository, freezes a contribution-grounded claim and author-supported protocol, preserves the required aggregation, and evaluates execution on ROCm including CUDA-kernel fidelity within a practical single-GPU budget.

\textbf{Research-code reproduction on ROCm.} Repo2ROCm is the closest prior system, introducing an agentic workflow for reproducing research repositories on AMD GPUs \citep{sarkar-etal-2026-repo2rocm}. Repo2Reproduce extends this direction with branch-specific reproduction ladders, bidirectional scientific--configuration reconciliation, fidelity-preserving kernel porting, controller-owned execution, and a claim-level benchmark.

\textbf{GPU portability and kernel generation.} HIP and HIPIFY support source-level migration of CUDA applications to AMD GPUs, but automated translation may require semantic repairs and architecture-specific optimization \citep{amd2026hipporting, amd2026hipify, jin2023cupbopamd}. Triton provides a portable language for targeted GPU-kernel rewrites \citep{tillet2019triton}. GEAK uses an agentic feedback loop to generate and optimize Triton kernels for AMD GPUs \citep{wang2025geak}. Repo2Reproduce does not replace these tools; it determines when they are appropriate in a scientific reproduction and independently validates whether their output may be retained.

\section{Issues Observed with General-Purpose Coding Agents}
\label{sec:baseline-issues}

\subsection{Issue 1: Agents Should Not Own Workflow State}
\label{sec:lesson-workflow-state}

In our baseline experiments, a general-purpose coding agent was responsible for the complete reproduction process, including selecting an experiment, preparing the environment, executing it, and evaluating the result. We observed agents skipping required steps in the reproduction workflow, performing tasks in the wrong order, and carrying incomplete information from one step to the next. In some cases, they treated partial execution logs as final results and declared the reproduction complete before the experiment had finished. Repo2Reproduce therefore assigns workflow stage ordering, validation, retries, and completion decisions to a rule-based Python controller, while agents perform bounded interpretation and diagnosis. At each stage, agents return typed outputs that are checked using schemas and validators. The controller then determines which stage runs next, whether a repair is allowed, and whether the experiment has completed successfully.

\textbf{Example: CoMRes.} The baseline agent launched the required five-seed ETTh1 experiment but ended its session after only the first seed completed while the second was still running \citep{comres}. Because workflow completion depended on the agent session and no rule-based controller verified that all five seed outputs existed, the agent's zero exit code triggered cleanup of the active container. The remaining seeds never ran, and no five-seed aggregate was produced.

\subsection{Issue 2: Convenient Configuration Is Not Scientific Evidence}
\label{sec:lesson-configuration}

Scientific settings are commonly distributed across prose, tables, appendices, README files, configuration files, and code defaults. General-purpose agents often selected readily available commands or default values without verifying that they matched the experiment settings reported in the paper. Repo2Reproduce addresses this problem by first recording the selected paper result and its author-reported settings, such as the dataset, model, checkpoint, seeds, and metric, in a fixed target specification. It then verifies that the execution uses these settings and that every scientifically relevant value used by the code is supported by the paper or explicitly identified as a conflict, missing detail, or code-derived value.

\textbf{Example: CoGS.} For the five-seed \(d=23\) experiment, the paper reported a learning rate of \(0.01\), while the repository README specified \(0.002\) \citep{cogs}. The baseline agent followed the README value. This illustrates how experimental settings distributed across multiple sources can conflict, causing an agent to execute a different experiment and produce a result that is not comparable with the paper.

\subsection{Issue 3: Correctness Does Not Guarantee Performance Portability}
\label{sec:lesson-performance-portability}

CUDA-to-ROCm migration has two distinct outcomes. A translated or rewritten kernel may preserve the operation numerically while failing to reproduce an architecture-specific speed claim. Repo2Reproduce therefore accepts a port only after numerical parity, records performance agreement separately, and treats optimization as a subsequent optional stage. For eligible Triton rewrites, the system can use GEAK as an external optimization tool, but Repo2Reproduce retains authority over task construction, measurements, acceptance, provenance, and rollback. This integration aims to reduce performance gaps; the benchmark in this paper does not yet establish that GEAK closes them.

\textbf{Example: SageAttention.} The ROCm port produced outputs that closely matched the reference implementation, showing that the intended attention computation was preserved \citep{sageattention}. However, it processed inputs at only \(54\%\) of the speed of the local FlashAttention2 implementation, whereas the paper reported that its original kernel was \(1.77\times\) faster than FlashAttention2. This case shows that a numerically correct port may still fail to reproduce the reported performance.

\section{System Architecture}

The Repo2Reproduce architecture directly reflects the three lessons from our baseline experiments in Section~\ref{sec:baseline-issues}. Controller-owned execution addresses skipped steps and premature completion, Bidirectional Configuration Reconciliation addresses conflicting experimental settings, and separate correctness and performance validation addresses hardware-portability failures. Repo2Reproduce receives a research paper, the URL of its official code repository, and an optional user-specified target experiment to reproduce. It produces a sequence of structured artifacts that document the reproduction from selection to final evaluation. The \emph{TargetContract} identifies the experiment, paper-reported result, metric, and author-specified protocol. The \emph{ConfigurationAudit} records paper-specified requirements for the selected experiment, corresponding code paths, selected experimental settings, and unresolved conflicts. The \emph{ExecutionManifest} specifies the container, dependencies, launch script, expected outputs, timeout, and metric extractor. Execution, repair, porting, and optional optimization records preserve every attempted change and outcome. The final report compares the measured value with the fixed paper target and links its verdict to these authoritative artifacts.

\begin{figure*}[t]
\centering
\includegraphics[width=0.98\linewidth]{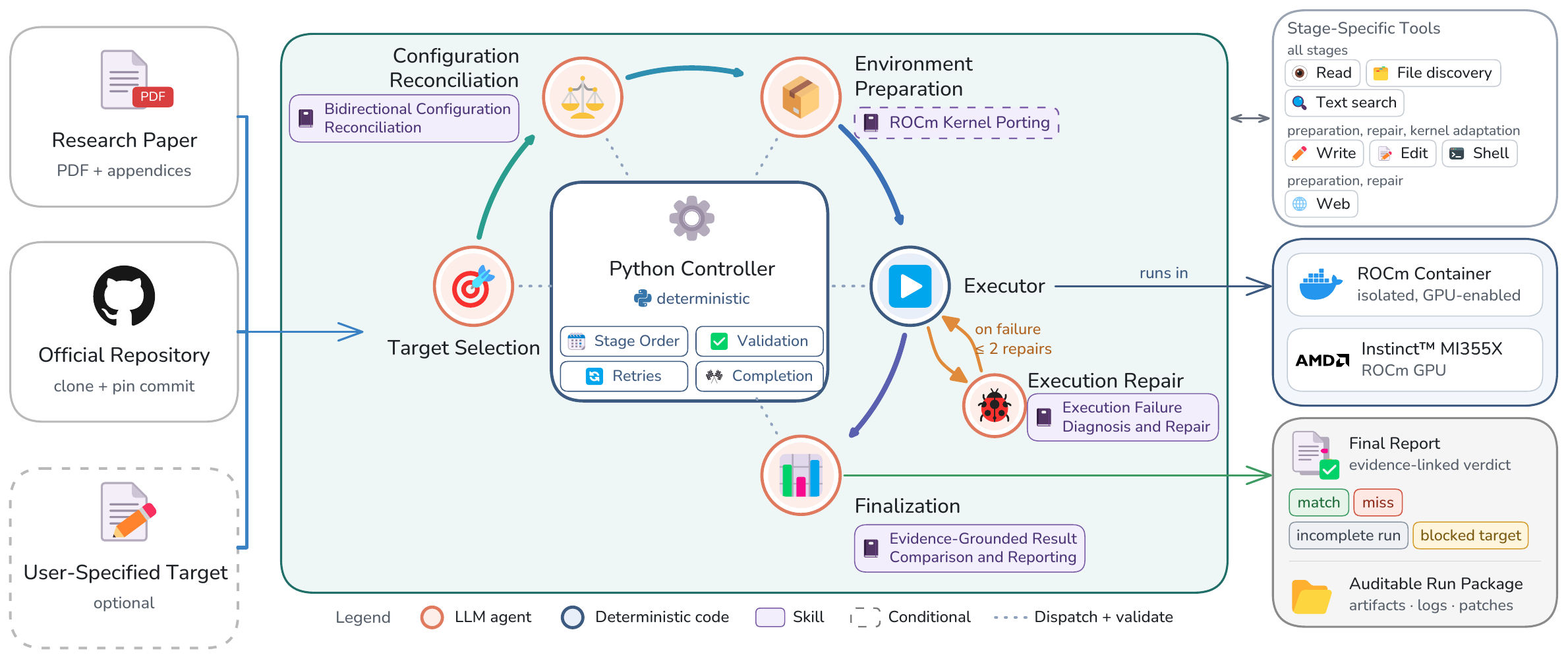}
\caption{Repo2Reproduce architecture. The paper and repository are transformed into a frozen target, reconciled scientific configuration, and ROCm execution package. A controller owns stage transitions, validation, bounded repair, execution completion, and finalization. Agents and stage-specific tools operate over persisted artifacts rather than carrying mutable workflow state implicitly in an LLM context.}
\label{fig:repo2reproduce-architecture}
\end{figure*}

Each run is performed in an isolated directory containing the parsed paper, pinned repository checkout, manifests, logs, patches, and experimental outputs. Persisting these artifacts makes every stage transition inspectable and allows an interrupted run to resume from the first missing or invalid stage. Figure~\ref{fig:repo2reproduce-architecture} presents the end-to-end architecture and the flow of evidence between stages.

\subsection{Target Experiment Selection}

The Target Experiment Selection Agent reads the entire paper, including appendices, but does not inspect or execute the repository at this stage. If the user requests a target, the agent follows that result exactly. Otherwise, it selects one numerical result representing a central contribution. It records the result, metric, paper value, aggregation, and every author-stated protocol detail including dataset, split, model, checkpoint, seeds, sample count, and evaluation coverage when available. Each requirement includes a verbatim quotation and paper locator. Missing details remain explicit warnings rather than being filled with repository defaults. The resulting \emph{TargetContract} defines what is to be reproduced.

\subsection{Configuration Reconciliation}

The configuration conflicts observed in Section~\ref{sec:lesson-configuration} motivated the purpose-built \textbf{Bidirectional Configuration Reconciliation} skill. Once the target experiment is fixed, the Configuration Reconciliation Agent applies this skill to prevent convenient repository defaults from silently replacing author-reported settings and to determine the exact settings required for execution. The skill provides reproduction-specific reasoning guidance and a typed output schema that require the agent to examine both paper and code evidence. It first traces the selected repository entry point and execution path to identify every scientifically relevant input consumed by the code, including the dataset and split, preprocessing, model, checkpoint, optimization settings, seeds, evaluation parameters, metric, and aggregation procedure.

The skill is bidirectional because it performs two independent reconciliation passes. In the \textbf{code-to-paper pass}, each setting used by the code is compared with the corresponding value or description in the paper. In the \textbf{paper-to-code pass}, every setting reported by the authors for the selected experiment is verified against the repository to determine whether it is implemented and applied during execution. When the paper and repository disagree, the paper value is selected whenever the implementation supports it. Values omitted by the paper are explicitly recorded as code-derived values, while unsupported paper settings and unresolved conflicts remain visible rather than being silently replaced.

The skill produces a \emph{ConfigurationAudit} that records the paper value, repository value, selected value, supporting evidence, and how the value is supplied to the experiment, such as through a command-line argument, configuration key, checkpoint, or data artifact. The controller validates this audit before environment preparation and prevents subsequent stages from changing the resolved scientific settings without reporting the change.

\subsection{Environment Preparation}

The Environment Preparation Agent receives the \emph{TargetContract} and validated \emph{ConfigurationAudit} and prepares the repository for execution. It creates the container definition, pins dependencies, prepares the launch script, defines the expected outputs and metric-extraction rule, and runs a bounded smoke test. Operational details such as package versions and file paths may be adapted, but the selected dataset, model, checkpoint, seeds, metric, sample count, and aggregation procedure cannot be changed.

The correctness and performance gap observed in Section~\ref{sec:lesson-performance-portability} motivated the purpose-built \textbf{ROCm Kernel-Porting} skill and separate validation of these two outcomes. When the selected experiment depends on CUDA-specific code, the Environment Preparation Agent applies this skill to produce a numerically correct ROCm implementation before evaluating its performance separately. The skill uses the \texttt{port-scan} tool to locate source files and build components that prevent ROCm execution. It then uses \texttt{port-hipify}, based on AMD HIPIFY, to translate compatible CUDA code and report the parts that still require modification \citep{amd2026hipify}. Based on these reports, the skill follows a four-level procedure:

\begin{enumerate}
\setlength{\itemsep}{0pt}
\item \textbf{Existing ROCm support:} reuse an official or upstream ROCm implementation.
\item \textbf{Portable repository path:} use an equivalent GPU implementation already provided by the repository.
\item \textbf{HIPIFY with repairs:} translate the CUDA code and correct the remaining compatibility problems.
\item \textbf{Targeted kernel rewrite:} rewrite only the code that cannot be translated using a ROCm-compatible kernel implementation.
\end{enumerate}

The agent stops at the first strategy that produces a working implementation with matching numerical behavior. Compilation alone is not treated as successful porting. The ported operation and a trusted reference are run on the same experiment-relevant inputs, and their outputs are compared using a defined error tolerance. A portable framework implementation may provide the reference output, but it cannot replace a custom kernel when that kernel is part of the experiment being reproduced. The system retains the scan reports, translation reports, source patches, and numerical-comparison results. Matching numerical behavior establishes functional correctness but does not guarantee equivalent performance across GPU architectures.

The output of environment preparation is an \emph{ExecutionManifest} containing the validated source, container, launch script, timeout, expected outputs, reconciled scientific configuration, and metric extractor. The controller validates this manifest and verifies that environment preparation has not changed the selected experiment or its scientific settings.

For an eligible Triton port that passes numerical validation but fails to reproduce a speed-oriented paper result, Repo2Reproduce can later invoke \textbf{GEAK} as an existing external optimization tool \citep{wang2025geak}. The system provides GEAK only with the selected kernel sources and fixed correctness and performance tests. It applies the proposed patch to a fresh source copy, rejects changes outside the kernel, rechecks numerical correctness and performance, rebuilds the environment, and reruns the complete experiment. The patch is retained only when all checks pass. If any check fails, the original port is restored. Repo2Reproduce uses GEAK's optimization capability but does not claim GEAK's kernel-generation method as its own contribution.

\subsection{Controller-Owned Execution and Repair}

The skipped steps and premature completion observed in Section~\ref{sec:lesson-workflow-state} motivated controller-owned execution. Instead of allowing the agent session to determine whether an experiment has finished, the rule-based executor runs the validated \emph{ExecutionManifest}, waits for termination, and verifies the expected outputs. It classifies the run as succeeded, failed, timed out, or blocked and extracts the reproduced metric. A detached process, smoke test, or plausible intermediate log is not accepted as a completed reproduction.

When a run fails, the Execution Repair Agent applies the purpose-built \textbf{Execution Failure Diagnosis and Repair} skill. The skill examines the complete execution log, missing outputs, environment and execution manifests, repository state, and previous repair attempts to identify the cause of failure. It then proposes the smallest targeted correction needed to continue the experiment. Permitted repairs include dependency conflicts, container build failures, incorrect launch commands, generated configuration errors, metric-extraction problems, and minimal platform-specific source changes.

The skill is not allowed to change the selected experiment, dataset, scientific settings, metric, seeds, sample count, evaluation procedure, or aggregation method. Its typed output records the diagnosis, modified files, source patch, and smoke-test evidence. The controller verifies that the \emph{TargetContract} and \emph{ConfigurationAudit} remain unchanged, checks the proposed patch, and permits another full execution only after the repair passes validation.

The controller allows at most two repairs, resulting in no more than three full execution attempts. Each attempt is archived separately with its logs, outputs, and applied patch so that stale results cannot be mistaken for the latest run. Execution stops after success, an invalid or ineffective repair, a repeated failure, or exhaustion of the repair budget.

\subsection{Finalization}

The Finalization Agent applies the purpose-built \textbf{Evidence-Grounded Result Comparison and Reporting} skill. It receives the \emph{TargetContract}, \emph{ConfigurationAudit}, execution artifacts, and extracted metric. Before comparing values, the skill verifies that the reproduced result uses the same dataset, metric, experimental settings, and aggregation procedure as the selected paper result.

The skill supports individual values, vectors, intervals, and multi-run aggregates. It records the paper and reproduced values, comparison method, configuration deviations, unresolved ambiguities, execution status, and supporting evidence in a structured final report. The final outcome is reported as a match, miss, incomplete run, or blocked target. These checks prevent the agent from declaring success using a different result, metric, or experimental setting.





\section{Repo2ReproduceBench}

Guided by the needs of ML modeling and ML systems researchers and engineers at AMD, Repo2ReproduceBench evaluates whether an agent can reproduce a paper-reported result from the paper and its official repository, rather than merely make the repository execute. Modeling researchers need to determine whether a central empirical claim can be recovered under the authors' scientific settings. Systems researchers and engineers additionally need to determine whether the released artifact can be built, executed end to end, and adapted to the available software and accelerator environment. These needs shaped our selection of conferences, research domains, and task types. The benchmark therefore combines scientific claim recovery with practical systems work such as dependency resolution, environment construction, complete experiment execution, metric extraction, and, when required, GPU-kernel porting.

\paragraph{Candidate collection and curation.}
Based on these internal deployment needs, we began with recent papers from ICML 2025, ICLR 2025, NeurIPS 2025, and the 2025 ACL ecosystem together with their author-released repositories. We sought papers with measurable central claims and repositories representative of the modeling and systems workloads relevant to AMD researchers. We considered research-domain diversity separately from execution-workflow diversity so that the benchmark would not be dominated by one model family, dataset type, or form of experiment.

\paragraph{Filtering criteria.}
A paper and its repository were included only when they satisfied the following criteria:

\begin{itemize}
\setlength{\itemsep}{0pt}
\item \textbf{Official implementation:} the repository is released or explicitly identified by the paper's authors.
\item \textbf{Claim-level target:} the paper reports at least one central numerical result that can be tied to a specific experiment, metric, and repository execution path.
\item \textbf{Accessible artifacts:} the required source code, datasets, checkpoints, models, and evaluation resources are publicly accessible without private credentials or services.
\item \textbf{Meaningful execution:} reproducing the selected result requires running the paper's method rather than only a setup check, smoke test, or unrelated demonstration.
\item \textbf{Practical compute:} Core experiment must be executable using the available AMD Instinct\textsuperscript{TM} MI355X GPUs within a practical compute budget. Of the 25 tasks, 22 can be completed on a single GPU within six hours without mandatory distributed execution, while the remaining three require multiple GPUs and up to 12 hours.
\item \textbf{Workflow coverage:} the selected set collectively covers training, adaptation, inference, evaluation, certification, profiling, and post-training workflows.
\item \textbf{Scientific diversity:} the selected set spans NLP, graph learning, time series, computer vision, generative modeling, machine-learning theory, and efficient ML.
\item \textbf{Portability coverage:} two tasks are intentionally selected because their central result depends on CUDA-specific kernels, allowing the benchmark to evaluate functional and performance portability.
\end{itemize}

\paragraph{Benchmark composition.}
The final benchmark contains 25 tasks, each pairing a paper with its repository: ten from ICML, seven from ICLR, four from NeurIPS, and four from the ACL ecosystem. It includes seven NLP papers, four graph-learning papers, four time-series papers, three computer-vision papers, three machine-learning theory or generative-modeling papers, and four efficient-ML or LLM-compression papers. The workflows include full and multi-seed training, checkpoint evaluation, multimodal fine-tuning, unsupervised reconstruction, distillation, probabilistic forecasting, continual test-time adaptation, robustness certification, model reprogramming, post-training quantization, prompted LLM evaluation, generative-model sampling, profiling, and GPU-kernel porting.

\paragraph{Task definition and outcome rules.}
For every admitted paper, we define one reproduction task around a numerical result that represents a central contribution while remaining feasible under the benchmark budget. The task records the paper value, metric, scientific settings, aggregation procedure, and agreement rule before execution. The same paper target and repository are used for both Repo2Reproduce and the general-purpose coding-agent baseline. Each task is classified as a \textbf{match}, \textbf{miss}, or \textbf{incomplete}. For a scalar result, the relative error is

\[
E_{\mathrm{rel}} =
\frac{\left|m_{\mathrm{run}}-m_{\mathrm{paper}}\right|}
     {\max\left(\left|m_{\mathrm{paper}}\right|,\epsilon\right)},
\]

where \(m_{\mathrm{run}}\) is the reproduced value, \(m_{\mathrm{paper}}\) is the paper-reported value, and \(\epsilon\) prevents division by zero. A completed scalar result is considered a match when

\[
E_{\mathrm{rel}} \leq \tau,
\]

where \(\tau\) is the accepted error threshold. We use \(\tau=0.05\) in this study. When the selected claim reports an improvement over a named baseline, satisfying the error threshold alone is insufficient: the reproduced result must also preserve the reported advantage under a comparable dataset, configuration, metric, and evaluation protocol. Vector, interval, structural, and aggregated results use predeclared task-specific agreement rules. A completed comparable result outside its agreement rule is a miss, whereas a failed run, partial protocol, incomplete seed set, or absent comparable output is classified as incomplete.

\paragraph{Portability-focused tasks.}
NSNQuant and SageAttention specifically evaluate cases in which the selected contribution depends on a custom CUDA kernel that cannot execute directly on AMD hardware \citep{nsnquant,sageattention}. These tasks remain part of the same 22-task benchmark but are additionally assessed along two dimensions. \textbf{Kernel fidelity} requires a GPU-kernel implementation, a source-to-port record, and numerical agreement with a trusted reference under a task-specific tolerance. \textbf{Performance agreement} compares the locally measured throughput, speedup, or overhead ratio with the corresponding claim reported in the paper. Reporting these dimensions separately prevents a numerically correct but poorly optimized port from being presented as a complete performance reproduction.

\begin{figure*}[h]
  \centering
  \includegraphics[width=0.95\linewidth]{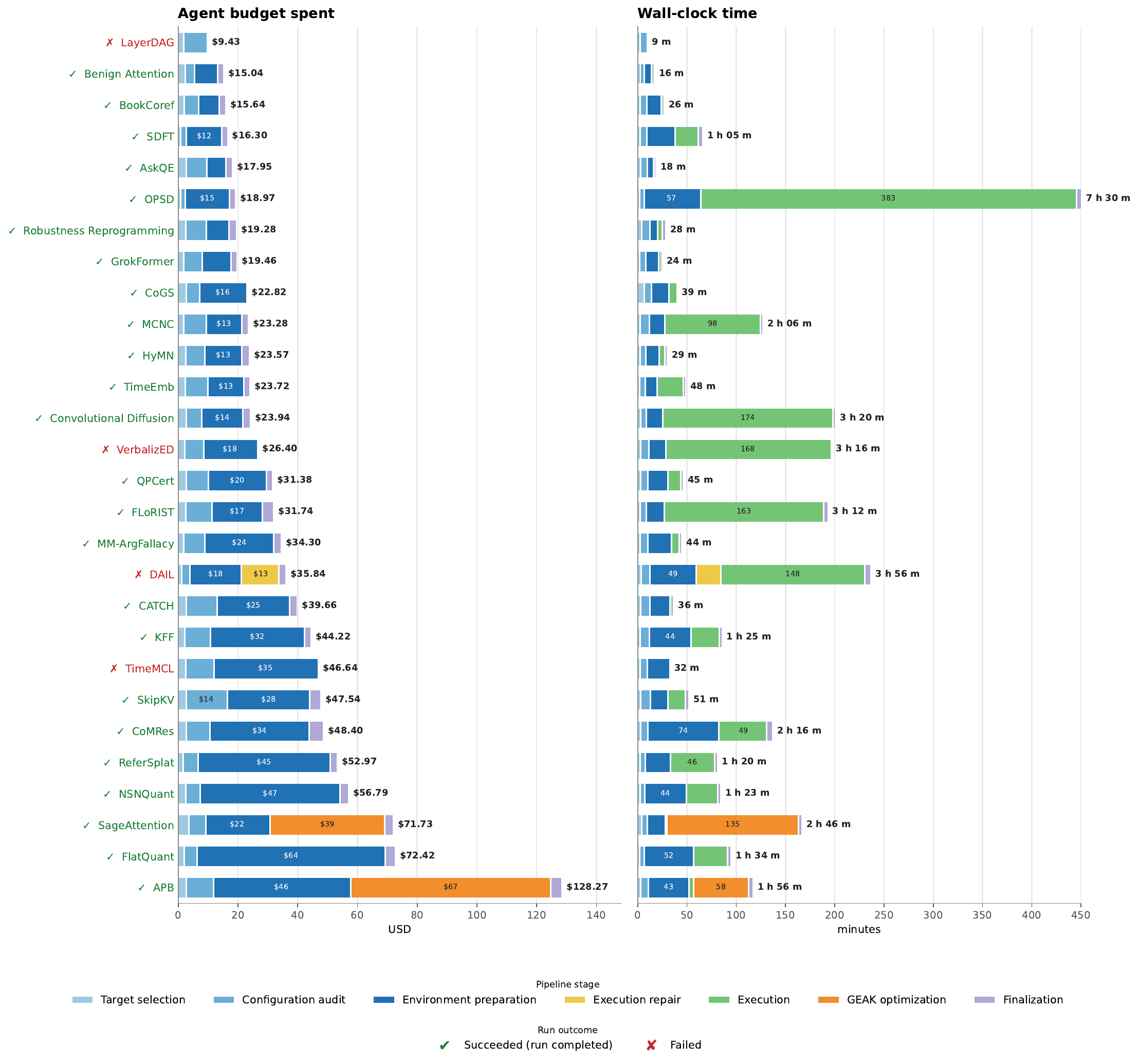}
  \caption{Agent budget (left, USD) and wall-clock time (right) consumed by Repo2Reproduce for each of the 25 papers, broken down by pipeline stage. Papers are ordered by cost of running Repo2Reproduce. Execution time is not charged to the agent budget. GEAK kernel optimization was run only for APB and SageAttention.}
  \label{fig:budget-time}
\end{figure*}

\section{Experimental Setup}

We compare Repo2Reproduce against a general-purpose coding-agent baseline.
Both the baseline and Repo2Reproduce use Claude Code v2.1.280 through the
Claude Agent SDK v0.2.181, with Claude Opus 4.8 as the underlying model. Both
systems receive the same paper, official repository, and optionally target experiment.

Experiments are executed on AMD Instinct\textsuperscript{TM} MI355X accelerators. Three multi-GPU
training tasks are assigned eight GPUs each, while the remaining tasks are
assigned one GPU. Each run has a total agent budget of \$100, with a limit of
200 turns per agent session. Of the 25 Repo2ReproduceBench tasks, the
single-GPU tasks receive a six-hour execution limit, while the three multi-GPU
training tasks receive twelve hours.

\section{Results and Discussion}
\subsection{Quantitative Evaluation}
Table~\ref{tab:core} reports the paired outcomes across all 25 Repo2ReproduceBench tasks.
The Claude Code baseline matches 13 targets, misses nine, and leaves three incomplete. Repo2Reproduce matches 21 targets, misses four, and leaves none incomplete. Its claim-level match rate is therefore 84\%, compared with 52\% for the baseline. These
measurements quantify the integrated system under the benchmark protocol; they do not
isolate the causal effect of an individual skill, tool, or validation rule.

\begin{table}[t]

\centering
\small
\caption{Claim-level reproduction outcomes for the Claude Code baseline  and our Repo2Reproduce agent across all 25 Repo2ReproduceBench tasks. Both use Claude Opus 4.8 for the LLM calls}
\label{tab:core}
\setlength{\tabcolsep}{2.5pt}
\begin{tabular}{@{}lrrr@{}}
\toprule
System & Match & Miss & Incomplete \\
\midrule
Claude Code (baseline) & 13 (52\%) & 9 (36\%) & 3 (12\%) \\
Repo2Reproduce & 21 (84\%) & 4 (16\%) & 0 (0\%) \\
\bottomrule
\end{tabular}

\end{table}

The specific portability-focused tasks execute a GPU-kernel implementation and satisfy their recorded numerical-parity criteria. Performance agreement is mixed. The source papers report NVIDIA measurements whereas the reproductions use AMD GPUs, so these ratios characterize the current ports and local baselines rather than architecture-independent equivalence. For SageAttention, GEAK improves separately packaged kernels, but the complete pipeline does not reproduce the paper's reported speedup. 

In \autoref{fig:budget-time}, we also show the agent budget (left, in US Dollars) and wall-clock time (right, in minutes) consumed by Repo2Reproduce for each of the 25 papers, broken down by
pipeline stage.



\subsection{Reproduction Case Studies}
\label{sec:case-studies}

We use representative cases to show how Repo2Reproduce addresses configuration conflicts,
incomplete execution, claim-level interpretation, and cross-hardware portability. For
each case, we identify the selected paper result, the baseline outcome, the relevant
Repo2Reproduce skill, tool, or design mechanism, and the final comparison.

\subsubsection{Recovering Author-Reported Experimental Settings}

\paragraph{CoGS.}
CoGS studies how neural networks compose global solutions through learned algebraic
objects \citep{cogs}. The selected target is the five-seed \(d=23\) experiment from
Table 2, which reports the solution-distribution vector \(47.07/11.31/39.80/1.82\) and
\(\mathrm{err}_6=4.80\). The baseline selected the README learning rate of \(0.002\)
instead of the paper-supported value of \(0.01\), then compared stale notebook values
rather than its own output and produced no valid paper-comparable result. The
\emph{Bidirectional Configuration Reconciliation} skill identified the conflict,
mapped \(0.01\) to the executable configuration, and preserved the remaining
paper-reported settings. Repo2Reproduce completed all five seeds, reproduced the four
distribution values exactly, and obtained \(\mathrm{err}_6=4.82\), a \(0.42\%\)
difference from the target.

\paragraph{Convolutional Diffusion.}
Convolutional Diffusion develops an analytic explanation of creativity in convolutional
diffusion models \citep{convolutionaldiffusion}. The selected Table 1 MNIST experiment
reports median pixelwise Pearson correlation \(r=0.94\) over 100 samples using 150
network steps. The baseline evaluated only 50 samples and reported \(r^2=0.858\), which
changes both the required sample count and the metric. The \emph{Bidirectional
Configuration Reconciliation} skill recovered the sample count, unsquared metric, and
network-step setting and mapped them to the evaluation command. Repo2Reproduce completed
three 100-sample runs and obtained \(r=0.927941 \pm 0.000248\), a \(1.28\%\) difference
from the paper target.

\paragraph{Self-Distillation Fine-Tuning.}
\emph{Self-Distillation Enables Continual Learning} introduces on-policy Self-Distillation Fine-Tuning (SDFT) for acquiring new skills while preserving prior capabilities \citep{shenfeld2026selfdistillationenablescontinuallearning}. The selected target is the Qwen2.5-7B-Instruct Science Q\&A result from Table 5, where SDFT reports \(70.2\%\) accuracy compared with \(66.2\%\) for SFT. The baseline obtained \(66.27\%\), a \(5.60\%\) relative difference from the target and effectively no improvement over SFT. It used a single seed instead of the paper’s three-seed mean, limited training rollouts to 1024 rather than 2048 tokens, and converted the repository’s 10\% warmup ratio into 16 steps instead of using the paper-specified fixed 10 steps. It also replaced colocated vLLM generation with Hugging Face generation, which disabled the configured truncated importance-sampling correction, and replaced the released vLLM evaluator with a custom Hugging Face evaluator. The \emph{Bidirectional Configuration Reconciliation} skill identified the paper--code conflicts, restored the 2048-token rollout limit and fixed 10-step warmup, preserved colocated vLLM generation and importance-sampling correction on ROCm, and externally orchestrated the required three-seed aggregation. Repo2Reproduce obtained \(69.03\%\), a \(1.66\%\) relative difference from the paper target, while preserving SDFT’s reported advantage over SFT.

\subsubsection{Preventing Premature Experiment Termination}

\paragraph{CoMRes.}
CoMRes demonstrates the workflow-state failure described in
Section~\ref{sec:lesson-workflow-state}. It applies consensus promotion across multiple
resolutions to semi-supervised time-series forecasting \citep{comres}. The selected
ETTh1 experiment uses lookback and horizon 96 and reports a five-seed ensemble MSE of
\(0.379 \pm 0.001\), compared with \(0.382\) for the MRes baseline. The
general-purpose agent completed one seed, exited while the second was still running,
and produced no aggregate. Repo2Reproduce addresses this failure through
\emph{controller-owned workflow execution}. Its rule-based Python controller records
all five seeds and the aggregate as required outputs in the \emph{ExecutionManifest},
runs the experiment independently of the agent session, and refuses to declare
completion until those outputs are present and validated. The completed run produced
\(0.378143 \pm 0.001639\) MSE, a \(0.23\%\) difference from the target, while
preserving the paper's advantage over MRes.

\subsubsection{Preserving Comparative Claims During Evaluation}

\paragraph{GrokFormer.}
GrokFormer combines graph Fourier analysis with Kolmogorov-Arnold networks for node
classification \citep{grokformer}. The selected ten-run Cora result reports \(89.57\)
accuracy and claims an improvement over HiGCN at \(89.23\). The reproduced value was
\(88.8998\), only \(0.75\%\) below the target. The baseline classified it as a match
using numerical proximity alone. Repo2Reproduce's \emph{Evidence-Grounded Result
Comparison and Reporting} skill also checked the comparative claim and found that the
reproduced value no longer exceeded \(89.23\). It therefore returned a miss, preserving
the meaning of the paper's claim rather than reporting a misleading match.

\subsubsection{Cross-Hardware Reproduction from CUDA to ROCm}

For validated but slow ROCm kernel ports, Repo2Reproduce can invoke GEAK as an external
optimization tool \citep{wang2025geak}. GEAK uses inference-time sequential and parallel
scaling, so a larger optimization budget permits more candidate-generation and
refinement attempts and can increase the chance of finding a faster valid kernel.
Additional budget does not guarantee improvement. Repo2Reproduce independently checks
every proposed kernel for numerical correctness and performance before retaining it.

\paragraph{NSNQuant.}
NSNQuant introduces low-bit vector quantization to reduce KV-cache memory and improve
inference throughput \citep{nsnquant}. The selected experiment compares FP16 with
NSNQuant-2b and reports approximately \(3\times\) throughput with a \(4\times\) larger
batch size. The baseline did not produce a kernel-faithful ROCm implementation or a
comparable result. Repo2Reproduce used the \emph{ROCm Kernel-Porting} skill,
\texttt{port-scan}, HIPIFY, and targeted repairs to preserve the VQ kernel. Only
\(0.0488\%\) of 8,192 output codes differed from the reference, below the \(2\%\)
parity tolerance. On an MI325X, the port achieved \(4.46\times\) throughput and a
\(3\times\) larger batch size. It therefore preserved numerical behavior and exceeded
the paper's throughput ratio, but did not reproduce the reported batch-size ratio.

\paragraph{SageAttention.}
SageAttention proposes quantized attention kernels for accurate and efficient transformer
inference \citep{sageattention,sageattention2}. The selected experiment reports a \(1.77\times\) throughput advantage for its INT8 kernel over FlashAttention-2 on an RTX 4090. The baseline could not build the CUDA-specific implementation and produced no result. The \emph{ROCm Kernel-Porting} skill of Repo2Reproduce detected code that could not be translated directly and produced a Triton rewrite. The port achieved cosine similarity \(0.999921\) and relative L1 error \(0.0125\) against FlashAttention2, but reached only between \(140.7\) and \(142.7\) TOPS, compared with between \(324.9\) and \(326.4\) TOPS for FlashAttention-2 on the same AMD GPU. However, with GEAK raised the above Triton port to \(436.0\) TOPS, or \(1.13\times\) the local
FlashAttention-2 result. GEAK therefore recovered competitive local kernel performance but did not reproduce the paper's \(1.77\times\) advantage.

\paragraph{APB.}
APB accelerates distributed long-context prefill by passing compressed context blocks across GPUs \citep{apb}. The selected target is the \(34.07\) ms attention time per Transformer block reported in Table 16 for Llama-3.1-8B with a 128K-token input across eight A800 hosts. The original implementation relied on CUDA-specific attention kernels and could not run directly on AMD GPUs. The baseline agent did not produce a valid ROCm port and therefore yielded no comparable result. The \emph{ROCm Kernel-Porting} skill identified 114 translation blockers and produced a Triton rewrite with the required anchor and passing mask. The port matched an FP32 reference with relative \(L_2\) error \(2.1\times10^{-3}\). On the isolated per-host kernel shape, the paper, APB reduces attention time from \(664\) ms (FlashAttention-2 on A800) to \(34.07\) ms, a \(19.5\times\) reduction. On the MI325X, FlashAttention-2 takes \(287\) ms on the same input, and the GEAK-optimized APB kernel takes \(20.64\) ms, a \(13.9\times\) reduction successfully. 

\section{Limitations}

The 25-task aggregate evaluates the integrated system and does not isolate the causal
effect of every skill or tool. The qualitative cases reveal concrete failure modes, but
broader component ablations and repeated agent runs are needed. 

The 2\% tolerance rule is a reporting policy, not a statistical test, and paper results differ in run
variance, seed count, and metric semantics. The two portability-focused benchmark tasks
and the additional APB case are too few to characterize CUDA-to-ROCm migration
generally. Numerical parity does not ensure that a kernel is performance-optimized, and
cross-vendor timing comparisons remain architecture-dependent. The reported GEAK
improvements are kernel-specific and do not establish end-to-end gains across workloads.
A larger optimization budget permits more search but does not guarantee a faster valid
kernel. Finally, Repo2Reproduce is on an internal
deployment roadmap rather than in broad production use; user adoption, operational
reliability, cost, and organizational impact remain to be measured. Results use one
general-purpose-agent baseline; future work should include multiple models, repeated
stochastic runs, cost measurements, and blinded human review.

\section{Conclusion}

Repo2Reproduce treats reproduction as preservation of a scientific contract across
paper interpretation, repository analysis, environment preparation, execution, and
reporting. Three implementation lessons shaped the system: agents should not own
workflow state, convenient defaults are not scientific evidence, and functional
portability is not performance portability. Prompt-based skills interpret evidence,
while the controller owns stage transitions, typed validation, bounded repair,
execution completion, provenance, and rejection behavior.

On Repo2ReproduceBench, the system improves the core match rate from 52\% to 84\% and
reduces incomplete runs from three to zero. The porting extension further shows
that numerical fidelity and performance agreement are distinct outcomes. Repo2Reproduce
uses existing specialized tools, such as GEAK, within this controlled
methodology to further boost its performance in reproducing results. The next step
here is to expose this auditable workflow broadly within AMD and also the overall developer community while also improving on reliability, cost, and user experience in a range of different use cases.

\bibliography{custom}

@misc{shenfeld2026selfdistillationenablescontinuallearning,
      title={Self-Distillation Enables Continual Learning}, 
      author={Idan Shenfeld and Mehul Damani and Jonas Hübotter and Pulkit Agrawal},
      year={2026},
      eprint={2601.19897},
      archivePrefix={arXiv},
      primaryClass={cs.LG},
      url={https://arxiv.org/abs/2601.19897}, 
}

@article{gundersen2018state,
  title   = {State of the Art: Reproducibility in Artificial Intelligence},
  author  = {Gundersen, Odd Erik and Kjensmo, Sigbj{\o}rn},
  journal = {Proceedings of the AAAI Conference on Artificial Intelligence},
  volume  = {32},
  number  = {1},
  pages   = {1644--1651},
  year    = {2018},
  doi     = {10.1609/aaai.v32i1.11503},
  url     = {https://doi.org/10.1609/aaai.v32i1.11503}
}

@article{gundersen2018reproducible,
  title   = {On Reproducible {AI}: Towards Reproducible Research, Open Science, and Digital Scholarship in {AI} Publications},
  author  = {Gundersen, Odd Erik and Gil, Yolanda and Aha, David W.},
  journal = {AI Magazine},
  volume  = {39},
  number  = {3},
  pages   = {56--68},
  year    = {2018},
  doi     = {10.1609/aimag.v39i3.2816},
  url     = {https://doi.org/10.1609/aimag.v39i3.2816}
}

@article{pineau2021improving,
  title   = {Improving Reproducibility in Machine Learning Research (A Report from the {NeurIPS} 2019 Reproducibility Program)},
  author  = {Pineau, Joelle and Vincent-Lamarre, Philippe and Sinha, Koustuv and Larivi{\`e}re, Vincent and Beygelzimer, Alina and d'Alch{\'e}-Buc, Florence and Fox, Emily and Larochelle, Hugo},
  journal = {Journal of Machine Learning Research},
  volume  = {22},
  number  = {164},
  pages   = {1--20},
  year    = {2021},
  url     = {https://jmlr.org/papers/v22/20-303.html}
}

@inproceedings{jimenez2024swebench,
  title     = {{SWE}-bench: Can Language Models Resolve Real-world {GitHub} Issues?},
  author    = {Jimenez, Carlos E. and Yang, John and Wettig, Alexander and Yao, Shunyu and Pei, Kexin and Press, Ofir and Narasimhan, Karthik R.},
  booktitle = {The Twelfth International Conference on Learning Representations},
  year      = {2024},
  url       = {https://openreview.net/forum?id=VTF8yNQM66}
}

@inproceedings{huang2024mlagentbench,
  title     = {{MLAgentBench}: Evaluating Language Agents on Machine Learning Experimentation},
  author    = {Huang, Qian and Vora, Jian and Liang, Percy and Leskovec, Jure},
  booktitle = {Proceedings of the 41st International Conference on Machine Learning},
  series    = {Proceedings of Machine Learning Research},
  volume    = {235},
  pages     = {20271--20309},
  year      = {2024},
  publisher = {PMLR},
  url       = {https://proceedings.mlr.press/v235/huang24y.html}
}

@inproceedings{chan2025mlebench,
  title     = {{MLE}-bench: Evaluating Machine Learning Agents on Machine Learning Engineering},
  author    = {Chan, Jun Shern and Chowdhury, Neil and Jaffe, Oliver and Aung, James and Sherburn, Dane and Mays, Evan and Starace, Giulio and Liu, Kevin and Maksin, Leon and Patwardhan, Tejal and Weng, Lilian and M{\k{a}}dry, Aleksander},
  booktitle = {The Thirteenth International Conference on Learning Representations},
  year      = {2025},
  eprint    = {2410.07095},
  archivePrefix = {arXiv},
  url       = {https://openreview.net/forum?id=6s5uXNWGIh}
}

@inproceedings{starace2025paperbench,
  title     = {{PaperBench}: Evaluating {AI}'s Ability to Replicate {AI} Research},
  author    = {Starace, Giulio and Jaffe, Oliver and Sherburn, Dane and Aung, James and Chan, Jun Shern and Maksin, Leon and Dias, Rachel and Mays, Evan and Kinsella, Benjamin and Thompson, Wyatt and Heidecke, Johannes and Glaese, Amelia and Patwardhan, Tejal},
  booktitle = {Proceedings of the 42nd International Conference on Machine Learning},
  series    = {Proceedings of Machine Learning Research},
  volume    = {267},
  pages     = {56843--56873},
  year      = {2025},
  publisher = {PMLR},
  url       = {https://proceedings.mlr.press/v267/starace25a.html}
}

@inproceedings{yan2025lmrbench,
  title     = {{LMR}-{BENCH}: Evaluating {LLM} Agent's Ability on Reproducing Language Modeling Research},
  author    = {Yan, Shuo and Li, Ruochen and Luo, Ziming and Wang, Zimu and Li, Daoyang and Jing, Liqiang and He, Kaiyu and Wu, Peilin and Ni, Juntong and Michalopoulos, George and Zhang, Yue and Zhang, Ziyang and Zhang, Mian and Chen, Zhiyu and Du, Xinya},
  booktitle = {Proceedings of the 2025 Conference on Empirical Methods in Natural Language Processing},
  pages     = {6164--6186},
  year      = {2025},
  publisher = {Association for Computational Linguistics},
  doi       = {10.18653/v1/2025.emnlp-main.314},
  url       = {https://aclanthology.org/2025.emnlp-main.314/}
}

@inproceedings{zhao2026autoreproduce,
  title     = {{AutoReproduce}: Automatic {AI} Experiment Reproduction with Paper Lineage},
  author    = {Zhao, Xuanle and Sang, Zilin and Li, Yuxuan and Shi, Qi and Zhao, Weilun and Wang, Shuo and Zhang, Duzhen and Han, Xu and Liu, Zhiyuan and Sun, Maosong},
  booktitle = {Proceedings of the 64th Annual Meeting of the Association for Computational Linguistics (Volume 1: Long Papers)},
  year      = {2026},
  eprint    = {2505.20662},
  archivePrefix = {arXiv},
  url       = {https://aclanthology.org/2026.acl-long.1001/}
}

@article{falck2026replicate,
  title   = {Training {AI} Scientists to Replicate Research},
  author  = {Falck, Damon and Sabri, Samer and Surina, Anja and Foster, Thom and Sims, Anya and Devlin, Sam and Rogers, Dylan and Collins, Tantum and Aleksiev, Kaloyan and Kirsch, Louis and Hughes, Edward},
  journal = {arXiv preprint arXiv:2608.13331},
  year    = {2026},
  eprint  = {2608.13331},
  archivePrefix = {arXiv},
  primaryClass = {cs.LG},
  url     = {https://arxiv.org/abs/2608.13331}
}

@inproceedings{sarkar-etal-2026-repo2rocm,
    title = "{REPO}2{ROCM}: An Agentic System for Reproducing Research Code on {AMD} {ROC}m {GPU}s",
    author = "Sarkar, Gaurav  and
      Pandey, Umang  and
      Brahma, Pratik Prabhanjan  and
      Liu, Zicheng  and
      Barsoum, Emad",
    editor = "Atanasova, Pepa  and
      Haffari, Gholamreza  and
      Wang, Minghan",
    booktitle = "Proceedings of the 2026 Conference on Empirical Methods in Natural Language Processing: Industry Track",
    month = oct,
    year = "2026",
    address = "Budapest, Hungary",
    publisher = "Association for Computational Linguistics",
    url = "https://aclanthology.org/2026.emnlp-industry.134/",
    doi = "10.18653/2026.emnlp-industry.134",
    pages = "2265--2278",
    ISBN = "979-8-89176-460-6"
}

@misc{amd2026hipporting,
  author       = {{Advanced Micro Devices, Inc.}},
  title        = {Porting {CUDA} Code to {HIP}},
  year         = {2026},
  howpublished = {AMD ROCm HIP documentation},
  url          = {https://rocm.docs.amd.com/projects/HIP/en/latest/how-to/hip_porting_guide.html},
  note         = {Accessed 2026-10-16}
}

@misc{amd2026hipify,
  author       = {{Advanced Micro Devices, Inc.}},
  title        = {{HIPIFY} Documentation},
  year         = {2026},
  howpublished = {AMD ROCm documentation},
  url          = {https://rocm.docs.amd.com/projects/HIPIFY/en/latest/},
  note         = {Accessed 2026-10-16}
}

@inproceedings{jin2023cupbopamd,
  title     = {{CuPBoP-AMD}: Extending {CUDA} to {AMD} Platforms},
  author    = {Chen, Jun and Zhou, Xule and Kim, Hyesoon},
  booktitle = {Proceedings of the SC '23 Workshops of the International Conference on High Performance Computing, Network, Storage, and Analysis},
  pages     = {1093--1104},
  year      = {2023},
  publisher = {Association for Computing Machinery},
  doi       = {10.1145/3624062.3624185},
  url       = {https://doi.org/10.1145/3624062.3624185}
}

@inproceedings{tillet2019triton,
  title     = {Triton: An Intermediate Language and Compiler for Tiled Neural Network Computations},
  author    = {Tillet, Philippe and Kung, H. T. and Cox, David},
  booktitle = {Proceedings of the 3rd ACM SIGPLAN International Workshop on Machine Learning and Programming Languages},
  pages     = {10--19},
  year      = {2019},
  publisher = {Association for Computing Machinery},
  doi       = {10.1145/3315508.3329973},
  url       = {https://doi.org/10.1145/3315508.3329973}
}

@inproceedings{qpcert,
  title     = {Exact Certification of (Graph) Neural Networks Against Label Poisoning},
  author    = {Sabanayagam, Mahalakshmi and Gosch, Lukas and G{\"u}nnemann, Stephan and Ghoshdastidar, Debarghya},
  booktitle = {The Thirteenth International Conference on Learning Representations},
  year      = {2025},
  eprint    = {2412.00537},
  archivePrefix = {arXiv},
  url       = {https://openreview.net/forum?id=d9aWa875kj}
}

@inproceedings{comres,
  title     = {{CoMRes}: Semi-Supervised Time Series Forecasting Utilizing Consensus Promotion of Multi-Resolution},
  author    = {Cho, Yunju and Lee, Jay-Yoon},
  booktitle = {The Thirteenth International Conference on Learning Representations},
  year      = {2025},
  url       = {https://openreview.net/forum?id=bRa4JLPzii}
}

@inproceedings{cogs,
  title     = {Composing Global Solutions to Reasoning Tasks via Algebraic Objects in Neural Nets},
  author    = {Tian, Yuandong},
  booktitle = {Advances in Neural Information Processing Systems},
  volume    = {38},
  year      = {2025},
  eprint    = {2410.01779},
  archivePrefix = {arXiv},
  url       = {https://proceedings.neurips.cc/paper_files/paper/2025/hash/666c3cae2f4d0cd796d2113fb797f38d-Abstract-Conference.html}
}

@inproceedings{catch,
  title     = {{CATCH}: Channel-Aware Multivariate Time Series Anomaly Detection via Frequency Patching},
  author    = {Wu, Xingjian and Qiu, Xiangfei and Li, Zhengyu and Wang, Yihang and Hu, Jilin and Guo, Chenjuan and Xiong, Hui and Yang, Bin},
  booktitle = {The Thirteenth International Conference on Learning Representations},
  year      = {2025},
  eprint    = {2410.12261},
  archivePrefix = {arXiv},
  url       = {https://proceedings.iclr.cc/paper_files/paper/2025/hash/2b25c39788e5cf11d3541de433ebf4c0-Abstract-Conference.html}
}

@inproceedings{kff,
  title     = {Class-aware Domain Knowledge Fusion and Fission for Continual Test-Time Adaptation},
  author    = {Zhou, Jiahuan and Zhu, Chao and Cui, Zhenyu and Liu, Zichen and Zou, Xu and Hua, Gang},
  booktitle = {Advances in Neural Information Processing Systems},
  volume    = {38},
  pages     = {62119--62143},
  year      = {2025},
  eprint    = {2510.12150},
  archivePrefix = {arXiv},
  url       = {https://proceedings.neurips.cc/paper_files/paper/2025/hash/50c456f7c4c22fc4f203f94eeb62fc3d-Abstract-Conference.html}
}

@inproceedings{convolutionaldiffusion,
  title     = {An Analytic Theory of Creativity in Convolutional Diffusion Models},
  author    = {Kamb, Mason and Ganguli, Surya},
  booktitle = {Proceedings of the 42nd International Conference on Machine Learning},
  series    = {Proceedings of Machine Learning Research},
  volume    = {267},
  pages     = {28795--28831},
  year      = {2025},
  publisher = {PMLR},
  eprint    = {2412.20292},
  archivePrefix = {arXiv},
  url       = {https://proceedings.mlr.press/v267/kamb25a.html}
}

@inproceedings{refersplat,
  title     = {{ReferSplat}: Referring Segmentation in 3D Gaussian Splatting},
  author    = {He, Shuting and Jie, Guangquan and Wang, Changshuo and Zhou, Yun and Hu, Shuming and Li, Guanbin and Ding, Henghui},
  booktitle = {Proceedings of the 42nd International Conference on Machine Learning},
  series    = {Proceedings of Machine Learning Research},
  volume    = {267},
  pages     = {22456--22467},
  year      = {2025},
  publisher = {PMLR},
  eprint    = {2508.08252},
  archivePrefix = {arXiv},
  url       = {https://proceedings.mlr.press/v267/he25h.html}
}

@inproceedings{timeemb,
  title     = {{TimeEmb}: A Lightweight Static-Dynamic Disentanglement Framework for Time Series Forecasting},
  author    = {Xia, Mingyuan and Zhang, Chunxu and Zhang, Zijian and Miao, Hao and Liu, Qidong and Zhu, Yuanshao and Yang, Bo},
  booktitle = {Advances in Neural Information Processing Systems},
  volume    = {38},
  year      = {2025},
  eprint    = {2510.00461},
  archivePrefix = {arXiv},
  url       = {https://proceedings.neurips.cc/paper_files/paper/2025/hash/6e79ae23fe8a8bb15a2b2972053f4fc3-Abstract-Conference.html}
}

@inproceedings{mcnc,
  title     = {{MCNC}: Manifold-Constrained Reparameterization for Neural Compression},
  author    = {Thrash, Chayne and Andreas, Reed and Abbasi, Ali and Nooralinejad, Parsa and Abbasi Koohpayegani, Soroush and Pirsiavash, Hamed and Kolouri, Soheil},
  booktitle = {The Thirteenth International Conference on Learning Representations},
  year      = {2025},
  eprint    = {2406.19301},
  archivePrefix = {arXiv},
  url       = {https://proceedings.iclr.cc/paper_files/paper/2025/hash/2f63d2963526bdd9ff1b8bcc2dc9905a-Abstract-Conference.html}
}

@inproceedings{hymn,
  title     = {Balancing Efficiency and Expressiveness: Subgraph {GNN}s with Walk-Based Centrality},
  author    = {Southern, Joshua and Eitan, Yam and Bar-Shalom, Guy and Bronstein, Michael M. and Maron, Haggai and Frasca, Fabrizio},
  booktitle = {Proceedings of the 42nd International Conference on Machine Learning},
  series    = {Proceedings of Machine Learning Research},
  volume    = {267},
  pages     = {56615--56649},
  year      = {2025},
  publisher = {PMLR},
  eprint    = {2501.03113},
  archivePrefix = {arXiv},
  url       = {https://proceedings.mlr.press/v267/southern25a.html}
}

@inproceedings{grokformer,
  title     = {{GrokFormer}: Graph Fourier Kolmogorov-Arnold Transformers},
  author    = {Ai, Guoguo and Pang, Guansong and Qiao, Hezhe and Gao, Yuan and Yan, Hui},
  booktitle = {Proceedings of the 42nd International Conference on Machine Learning},
  series    = {Proceedings of Machine Learning Research},
  volume    = {267},
  pages     = {21277--21296},
  year      = {2025},
  publisher = {PMLR},
  eprint    = {2411.17296},
  archivePrefix = {arXiv},
  url       = {https://proceedings.mlr.press/v267/ai25d.html}
}

@inproceedings{timemcl,
  title     = {Winner-takes-all for Multivariate Probabilistic Time Series Forecasting},
  author    = {Cortes, Adrien and Rehm, Remi and Letzelter, Victor},
  booktitle = {Proceedings of the 42nd International Conference on Machine Learning},
  series    = {Proceedings of Machine Learning Research},
  volume    = {267},
  pages     = {11288--11312},
  year      = {2025},
  publisher = {PMLR},
  eprint    = {2506.05515},
  archivePrefix = {arXiv},
  url       = {https://proceedings.mlr.press/v267/cortes25b.html}
}

@inproceedings{flatquant,
  title     = {{FlatQuant}: Flatness Matters for {LLM} Quantization},
  author    = {Sun, Yuxuan and Liu, Ruikang and Bai, Haoli and Bao, Han and Zhao, Kang and Li, Yuening and Hu, Jiaxin and Yu, Xianzhi and Hou, Lu and Yuan, Chun and Jiang, Xin and Liu, Wulong and Yao, Jun},
  booktitle = {Proceedings of the 42nd International Conference on Machine Learning},
  series    = {Proceedings of Machine Learning Research},
  volume    = {267},
  pages     = {57587--57613},
  year      = {2025},
  publisher = {PMLR},
  eprint    = {2410.09426},
  archivePrefix = {arXiv},
  url       = {https://proceedings.mlr.press/v267/sun25l.html}
}

@inproceedings{nsnquant,
  title     = {{NSNQuant}: A Double Normalization Approach for Calibration-Free Low-Bit Vector Quantization of {KV} Cache},
  author    = {Son, Donghyun and Choi, Euntae and Yoo, Sungjoo},
  booktitle = {Advances in Neural Information Processing Systems},
  volume    = {38},
  pages     = {48151--48186},
  year      = {2025},
  eprint    = {2505.18231},
  archivePrefix = {arXiv},
  doi       = {10.52202/085713-1436},
  url       = {https://proceedings.neurips.cc/paper_files/paper/2025/hash/3d8ee933c215fbb7b4d1948ff4906299-Abstract-Conference.html}
}

@inproceedings{sageattention,
  title     = {{SageAttention}: Accurate 8-Bit Attention for Plug-and-play Inference Acceleration},
  author    = {Zhang, Jintao and Wei, Jia and Zhang, Pengle and Zhu, Jun and Chen, Jianfei},
  booktitle = {The Thirteenth International Conference on Learning Representations},
  year      = {2025},
  eprint    = {2410.02367},
  archivePrefix = {arXiv},
  url       = {https://proceedings.iclr.cc/paper_files/paper/2025/hash/b286c344d38e10d2466c0514b78e2f36-Abstract-Conference.html}
}

@inproceedings{sageattention2,
  title     = {{SageAttention2}: Efficient Attention with Thorough Outlier Smoothing and Per-thread {INT4} Quantization},
  author    = {Zhang, Jintao and Huang, Haofeng and Zhang, Pengle and Wei, Jia and Zhu, Jun and Chen, Jianfei},
  booktitle = {Proceedings of the 42nd International Conference on Machine Learning},
  series    = {Proceedings of Machine Learning Research},
  volume    = {267},
  pages     = {75097--75119},
  year      = {2025},
  publisher = {PMLR},
  eprint    = {2411.10958},
  archivePrefix = {arXiv},
  url       = {https://proceedings.mlr.press/v267/zhang25ae.html}
}

@article{wang2025geak,
  title         = {{GEAK}: Introducing Triton Kernel {AI} Agent \& Evaluation Benchmarks},
  author        = {Wang, Jianghui and Joshi, Vinay and Majumder, Saptarshi and Chao, Xu and Ding, Bin and Liu, Ziqiong and Brahma, Pratik Prabhanjan and Li, Dong and Liu, Zicheng and Barsoum, Emad},
  journal       = {arXiv preprint arXiv:2507.23194},
  year          = {2025},
  eprint        = {2507.23194},
  archivePrefix = {arXiv},
  primaryClass  = {cs.CL},
  doi           = {10.48550/arXiv.2507.23194},
  url           = {https://arxiv.org/abs/2507.23194}
}

@inproceedings{raff2019step,
  title     = {A Step Toward Quantifying Independently Reproducible Machine Learning Research},
  author    = {Raff, Edward},
  booktitle = {Advances in Neural Information Processing Systems},
  volume    = {32},
  pages     = {5485--5495},
  year      = {2019},
  url       = {https://proceedings.neurips.cc/paper/2019/hash/c429429bf1f2af051f2021dc92a8ebea-Abstract.html}
}

@misc{fostiropoulos2023reproducibilityrequiresconsolidatedartifacts,
      title={Reproducibility Requires Consolidated Artifacts}, 
      author={Iordanis Fostiropoulos and Bowman Brown and Laurent Itti},
      year={2023},
      eprint={2305.12571},
      archivePrefix={arXiv},
      primaryClass={cs.LG},
      url={https://arxiv.org/abs/2305.12571}, 
}

@inproceedings{apb,
  title     = {{APB}: Accelerating Distributed Long-Context Inference by Passing Compressed Context Blocks across {GPU}s},
  author    = {Huang, Yuxiang and Li, Mingye and Han, Xu and Xiao, Chaojun and Zhao, Weilin and Sun, Ao and Zhou, Hao and Zhou, Jie and Liu, Zhiyuan and Sun, Maosong},
  editor    = {Che, Wanxiang and Nabende, Joyce and Shutova, Ekaterina and Pilehvar, Mohammad Taher},
  booktitle = {Proceedings of the 63rd Annual Meeting of the {A}ssociation for {C}omputational {L}inguistics (Volume 1: Long Papers)},
  month     = jul,
  year      = {2025},
  address   = {Vienna, Austria},
  publisher = {Association for Computational Linguistics},
  url       = {https://aclanthology.org/2025.acl-long.525/},
  doi       = {10.18653/v1/2025.acl-long.525},
  pages     = {10708--10727},
  isbn      = {979-8-89176-251-0}
}

@inproceedings{florist,
  title     = {{FLoRIST}: Singular Value Thresholding for Efficient and Accurate Federated Fine-Tuning of Large Language Models},
  author    = {Ramesh, Hariharan and Dass, Jyotikrishna},
  booktitle = {Proceedings of Machine Learning and Systems (MLSys)},
  year      = {2026},
  address   = {Bellevue, WA, USA},
  url       = {https://proceedings.mlsys.org/paper_files/paper/2026/hash/f38cb4cf9a5eaa92b3cfa481832719c6-Abstract-Conference.html}
}

@inproceedings{skipkv,
  title     = {{SkipKV}: Selective Skipping of {KV} Generation and Storage for Efficient Inference with Large Reasoning Models},
  author    = {Tian, Jiayi and Azizi, Seyedarmin and Zhao, Yequan and Baghaei Potraghloo, Erfan and McPherson, Sean and Nittur Sridhar, Sharath and Wang, Zhengyang and Zhang, Zheng and Pedram, Massoud and Kundu, Souvik},
  booktitle = {Proceedings of Machine Learning and Systems (MLSys)},
  year      = {2026},
  address   = {Bellevue, WA, USA},
  url       = {https://proceedings.mlsys.org/paper_files/paper/2026/hash/45c1f6a8cbf2da59ebf2c802b4f742cd-Abstract-Conference.html}
}
\bibliographystyle{unsrtnat}

\appendix
\section{Appendix}
\label{app:benchmark-repositories}

For auditability, we list all 22 papers included in Repo2ReproduceBench together with their publication venues and official code repositories.

\subsection{Benchmark}

\begin{itemize}
\setlength{\itemsep}{0.8em}

\item \textbf{QPCert} (ICLR 2025): \emph{Exact Certification of (Graph) Neural Networks Against Label Poisoning}. Code: \href{https://github.com/saper0/qpcert}{link}.

\item \textbf{CoMRes} (ICLR 2025): \emph{Semi-Supervised Time Series Forecasting Utilizing Consensus Promotion of Multi-Resolution}. Code: \href{https://github.com/yjucho1/CoMRes}{link}.

\item \textbf{CoGS} (NeurIPS 2025): \emph{Composing Global Solutions to Reasoning Tasks via Algebraic Objects in Neural Nets}. Code: \href{https://github.com/facebookresearch/luckmatters/tree/yuandong3/ssl/real-dataset}{link}.

\item \textbf{MM-ArgFallacy} (ArgMining 2025): \emph{Leveraging Context for Multimodal Fallacy Classification in Political Debates}. Code: \href{https://github.com/alessiopittiglio/mm-argfallacy}{link}.

\item \textbf{CATCH} (ICLR 2025): \emph{Channel-Aware Multivariate Time Series Anomaly Detection via Frequency Patching}. Code: \href{https://github.com/decisionintelligence/CATCH}{link}.

\item \textbf{KFF} (NeurIPS 2025): \emph{Class-aware Domain Knowledge Fusion and Fission for Continual Test-Time Adaptation}. Code: \href{https://github.com/zhoujiahuan1991/NeurIPS2025-KFF}{link}.

\item \textbf{Convolutional Diffusion} (ICML 2025): \emph{An Analytic Theory of Creativity in Convolutional Diffusion Models}. Code: \href{https://github.com/Kambm/convolutional_diffusion}{link}.

\item \textbf{ReferSplat} (ICML 2025): \emph{Referring Segmentation in 3D Gaussian Splatting}. Code: \href{https://github.com/heshuting555/ReferSplat}{link}.

\item \textbf{Robustness Reprogramming} (ICLR 2025): \emph{Robustness Reprogramming for Representation Learning}. Code: \href{https://github.com/chris-hzc/Robustness-Reprogramming}{link}.

\item \textbf{TimeEmb} (NeurIPS 2025): \emph{A Lightweight Static-Dynamic Disentanglement Framework for Time Series Forecasting}. Code: \href{https://github.com/showmeon/TimeEmb}{link}.

\item \textbf{MCNC} (ICLR 2025): \emph{Manifold-Constrained Reparameterization for Neural Compression}. Code: \href{https://github.com/mint-vu/MCNC}{link}.

\item \textbf{HyMN} (ICML 2025): \emph{Balancing Efficiency and Expressiveness: Subgraph GNNs with Walk-Based Centrality}. Code: \href{https://github.com/jks17/HyMN}{link}.

\item \textbf{Benign Attention} (ICML 2025): \emph{Benign Overfitting in Token Selection of Attention Mechanism}. Code: \href{https://github.com/keitaroskmt/benign-attention}{link}.

\item \textbf{GrokFormer} (ICML 2025): \emph{Graph Fourier Kolmogorov-Arnold Transformers}. Code: \href{https://github.com/GGA23/GrokFormer}{link}.

\item \textbf{TimeMCL} (ICML 2025): \emph{Winner-takes-all for Multivariate Probabilistic Time Series Forecasting}. Code: \href{https://github.com/Victorletzelter/timeMCL}{link}.

\item \textbf{FlatQuant} (ICML 2025): \emph{Flatness Matters for LLM Quantization}. Code: \href{https://github.com/ruikangliu/FlatQuant}{link}.

\item \textbf{LayerDAG} (ICLR 2025): \emph{A Layerwise Autoregressive Diffusion Model for Directed Acyclic Graph Generation}. Code: \href{https://github.com/Graph-COM/LayerDAG}{link}.

\item \textbf{FLoRIST} (MLSys 2026): \emph{Singular Value Thresholding for Efficient and Accurate Federated Fine-Tuning of Large Language Models}. Code: \href{https://github.com/DASS-Lab-Group/FLoRIST}{link}.

\item \textbf{SkipKV} (MLSys 2026): \emph{Selective Skipping of KV Generation and Storage for Efficient Inference with Large Reasoning Models}. Code: \href{https://github.com/TTTTTTris/SkipKV}{link}.

\item \textbf{SageAttention2} (ICML 2025): \emph{SageAttention2: Efficient Attention with Thorough Outlier Smoothing and Per-thread INT4 Quantization}. Paper: \href{https://proceedings.mlr.press/v267/zhang25ae.html}{link}. Code: \href{https://github.com/thu-ml/SageAttention}{link}.

\item \textbf{NSNQuant} (NeurIPS 2025): \emph{NSNQuant: A Double Normalization Approach for Calibration-Free Low-Bit Vector Quantization of KV Cache}. Paper: \href{https://arxiv.org/abs/2505.18231}{link}. Code: \href{https://github.com/DHdroid/NSNQuant}{link}.

\item \textbf{APB} (ACL 2025): \emph{APB: Accelerating Distributed Long-Context Inference by Passing Compressed Context Blocks across GPUs}. Paper: \href{https://aclanthology.org/2025.acl-long.525/}{link}. Code: \href{https://github.com/thunlp/APB}{link}.

\item \textbf{SDFT} (ICML 2026): \emph{Self-Distillation Enables Continual Learning}. Paper: \href{https://proceedings.mlr.press/v306/shenfeld26a.html}{link}. Code: \href{https://github.com/idanshen/Self-Distillation}{link}.

\item \textbf{OPSD} (ICML 2026): \emph{Self-Distilled Reasoner: On-Policy Self-Distillation for Large Language Models}. Paper: \href{https://proceedings.mlr.press/v306/zhao26be.html}{link}. Code: \href{https://github.com/siyan-zhao/OPSD}{link}.

\item \textbf{SDPO} (ICML 2026): \emph{Reinforcement Learning via Self-Distillation}. Paper: \href{https://proceedings.mlr.press/v306/hubotter26a.html}{link}. Code: \href{https://github.com/lasgroup/SDPO}{link}.

\end{itemize}

\subsection{Skills}
\label{app:skills}
Repo2Reproduce uses three principal skills to preserve the scientific
intent of an experiment while agents inspect and modify research
repositories.

%
%
\begin{tcolorbox}[
  skillcard={ConfigBlue}{ConfigTint},
  title={01 \quad CONFIGURATION RECONCILIATION}
]
The Bidirectional Configuration Reconciliation skill constructs one
canonical ledger of the scientific inputs used by the selected
experiment. Paper values are preferred whenever the implementation can
accept them; conflicts and missing details remain explicit.
\begin{tcolorbox}[skillquote={ConfigBlue}]
\textbf{CODE $\rightarrow$ PAPER}\\
Every scientific input consumed by the selected code path is looked up
in the paper.\\[1mm]
\textbf{PAPER $\rightarrow$ CODE}\\
Every paper requirement for the selected target is located in the
repository.\\[1mm]
\textbf{SELECTION RULE}\\
Prefer the author-reported value whenever the existing implementation
can accept it.
\end{tcolorbox}
Each paper value must have a verbatim quotation and locator. Each code
value must have a repository-relative path and matching source snippet.
Code-derived defaults absent from the paper are reported as assumptions
rather than paper evidence.
\end{tcolorbox}

%
%
\begin{tcolorbox}[
  skillcard={PortPurple}{PortTint},
  title={02 \quad ROCm KERNEL PORTING}
]
\textcolor{PortPurple}{\textbf{Ordered porting and fallback policy.}}
The skill preserves the paper's computation, numerical formats, and
hyperparameters while adapting only the kernels reached by the selected
experiment.
\begin{tcolorbox}[strategybox={PortPurple}]
\textcolor{PortPurple}{\textbf{1. Existing ROCm support.}}
Use an official or upstream ROCm implementation of the same computation,
including an existing ROCm backend already used by the model. No rewrite
is performed when this path succeeds.
\smallskip
\textcolor{PortPurple}{\textbf{2. Portable repository path.}}
Use an existing Triton or other GPU-kernel implementation already
provided by the repository. Eager PyTorch operations do not qualify as
a port of a custom fused, quantized, or sparse kernel.
\smallskip
\textcolor{PortPurple}{\textbf{3. HIPIFY with targeted repairs.}}
Translate compatible CUDA sources using official AMD HIPIFY. Repair
remaining CUDA APIs, build flags, architecture checks, shared-memory
limits, and 32-lane assumptions before compiling with \texttt{hipcc}.
\smallskip
\textcolor{PortPurple}{\textbf{4. Targeted Triton rewrite.}}
When inline PTX, CUTLASS, or NVIDIA-specific instructions cannot be
translated, rewrite only the kernels launched by the selected experiment
in Triton. Data formats, packing, and accumulation precision remain
unchanged.
\end{tcolorbox}
\begin{tcolorbox}[skillquote={PortPurple}]
\textbf{NO SILENT FALLBACK}\\
A paper-specific kernel cannot be disabled or replaced by convenient
PyTorch code merely to make the experiment execute.\\[1mm]
\textbf{NUMERICAL ACCEPTANCE}\\
Compilation is insufficient. The port must match a trusted reference on
the experiment's shapes and data types within a predefined tolerance.\\[1mm]
\textbf{PERFORMANCE ACCEPTANCE}\\
For speed claims, the timed execution must reach the ported kernel.
Numerical fidelity and performance agreement are reported separately.
\end{tcolorbox}
PyTorch may construct inputs, provide the parity reference, or execute a
full-precision baseline, but it cannot replace the paper's custom kernel
in the reproduced path.
\end{tcolorbox}

%
%
\begin{tcolorbox}[
  skillcard={ResultTeal}{ResultTint},
  title={03 \quad RESULT COMPARISON}
]
The Evidence-Grounded Result Comparison skill compares the deterministic
execution result with the frozen paper target. It verifies the metric,
units, aggregation, required seeds or runs, accepted tolerance, and any
applicable baseline claim before assigning a verdict.
\begin{tcolorbox}[skillquote={ResultTeal}]
\textbf{run\_incomplete}\\
Execution failed or the required protocol did not complete.\\[1mm]
\textbf{needs\_review}\\
Units, aggregation, or comparison semantics remain ambiguous.\\[1mm]
\textbf{match}\\
The result is within tolerance and preserves the reported baseline
advantage when one applies.\\[1mm]
\textbf{miss}\\
The result is outside tolerance or loses the reported baseline
advantage.
\end{tcolorbox}
The final report also records paper-missing assumptions, configuration
deviations, operational repairs, implementation substitutions, and
unresolved evidence gaps.
\end{tcolorbox}

\subsection{Tools}
\label{app:tools}
\begin{tcolorbox}[
  skillcard={ToolAmber}{ToolTint},
  title={CORE TOOLS}
]
\textcolor{ToolAmber}{\textbf{Evidence inspection.}}
\texttt{Read}, \texttt{Glob}, and \texttt{Grep} inspect the parsed paper
and pinned repository without executing research code.
\smallskip
\textcolor{ToolAmber}{\textbf{Paper and repository intake.}}
OpenDataLoader PDF produces page-grounded Markdown and structured JSON.
Repository utilities clone and pin the official source and preserve a
pristine baseline for patch comparison.
\smallskip
\textcolor{ToolAmber}{\textbf{Kernel porting.}}
\texttt{port-scan} detects CUDA-specific constructs such as inline PTX,
CUTLASS dependencies, architecture checks, and warp-size assumptions.
\texttt{port-hipify} translates a repository copy using official AMD
HIPIFY without modifying the original checkout.
\smallskip
\textcolor{ToolAmber}{\textbf{Controlled execution.}}
Docker provides isolated ROCm execution. The deterministic executor
validates the manifest, waits for completion, checks the declared
outputs, and extracts the reproduced metric.
\smallskip
\textcolor{ToolAmber}{\textbf{Optional optimization.}}
GEAK may optimize an eligible Triton port after numerical parity has
passed. Its patch is retained only after independent correctness,
source-scope, and performance checks.
\end{tcolorbox}

\end{document}